\documentclass[10pt,twocolumn,letterpaper]{article}

\usepackage[pagenumbers]{cvpr} 

\renewcommand{\paragraph}[1]{\vspace{.4em}\noindent\textbf{#1.}}

\usepackage{multirow}
\usepackage{xspace}
\usepackage{microtype}
\newcommand{\ours}{AnySole\xspace}
\DeclareMathOperator*{\argmin}{arg\,min}
\newcommand{\pmstd}[1]{{\scriptsize$\pm$#1}}

\usepackage{stfloats}   

\definecolor{cvprblue}{rgb}{0.21,0.49,0.74}
\usepackage[pagebackref,breaklinks,colorlinks,allcolors=cvprblue]{hyperref}

\def\confName{CVPR}
\def\confYear{2027}

\title{AnySole: Visual-Tactile Human Motion Reconstruction under Visual Failure}

\author{%
Fang Yuxuan$^{1,*}$ \quad Zhe Li$^{1,*}$ \quad Shengyu Fang$^{2,*}$ \quad Yuxuan Hu$^{3}$ \\
Yezhen Wang$^{1}$ \quad Hoi Fan Au$^{1}$ \quad Zhirui Fang$^{4}$ \quad Zhiheng Li$^{1}$ \quad Xiu Li$^{1,\dagger}$ \\
{\small $^{1}$Tsinghua Shenzhen International Graduate School, Tsinghua University} \\
{\small $^{2}$Beijing Institute of Technology \quad $^{3}$School of Telecommunications Engineering, Xidian University} \\
{\small $^{4}$School of Electrical and Electronic Engineering, Nanyang Technological University} \\
{\small $^{*}$Equal contribution \quad $^{\dagger}$Corresponding author}%
}

\begin{document}
\twocolumn[{%
\renewcommand\twocolumn[1][]{#1}%
\maketitle
\begin{center}
  \centering
  \captionsetup{type=figure}
  \includegraphics[width=0.95\textwidth]{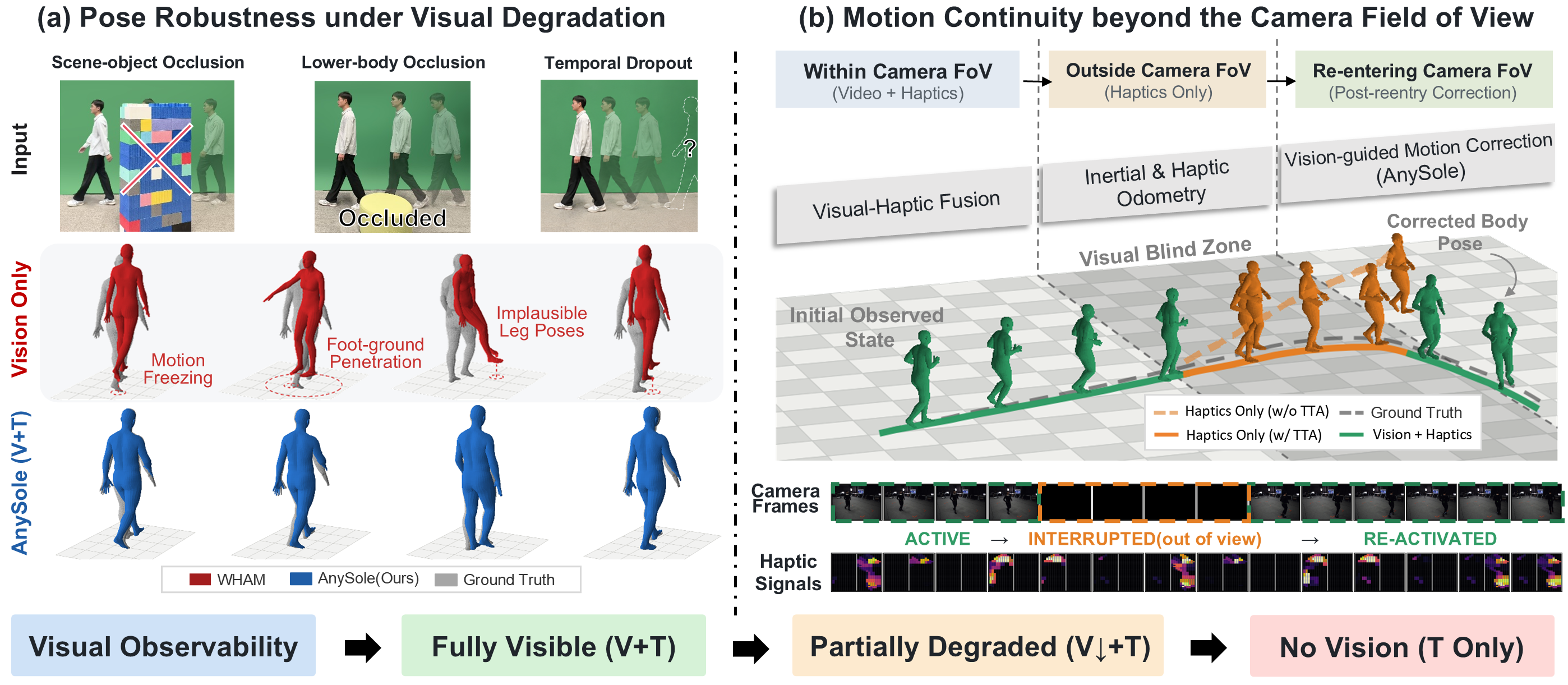}
  \captionof{figure}{Human motion reconstruction under visual failure.
  (a)~Under visual degradation such as scene-object occlusion, lower-body occlusion and temporal dropout, the vision-only method WHAM~\cite{shin2024wham} loses key evidence and exhibits motion freezing, foot--ground penetration and implausible leg poses; \ours maintains plausible pose estimates by exploiting tactile information.
  (b)~When vision is completely lost, \ours recovers pose and trajectory from tactile and inertial information alone, and corrects the motion with visual observations after the person re-enters the field of view.}
  \label{fig:teaser}
\end{center}%
\vspace{0.5em}
}]
\begin{abstract}
Human motion is driven by continuous physical interaction between the body and the environment.
Monocular vision struggles to observe this process when the body is occluded, leaves the field of view, or the video is interrupted, whereas wearable multimodal plantar sensors continuously record foot--ground contact and foot inertial information; how to keep recovering human motion as vision degrades and is eventually lost, however, still lacks systematic study.
We present \ours, a visual-tactile human motion reconstruction framework for visual failure.
\ours builds a unified motion representation with modality-specific encoding and shared motion decoding. Through modality-combination pre-training and visual-degradation-aware adaptation, the model fuses both modalities when vision is reliable, compensates for missing motion evidence with touch when vision degrades, and recovers body pose from plantar signals alone when vision is completely lost, while an independent tactile-inertial branch recovers the root trajectory.
On newly collected synchronized monocular video, plantar signals and motion capture data, we evaluate \ours under lower-body occlusion, scene occlusion and temporal dropout.
\ours improves motion reconstruction under visual degradation by exploiting touch, and continues to recover human pose and trajectory when vision is completely lost.
\end{abstract}

\section{Introduction}
\label{sec:intro}

Human motion reconstruction supports games, virtual reality, motion analysis and rehabilitation assessment.
Optical motion capture is accurate but requires multiple cameras and a dedicated venue; monocular video methods~\cite{kanazawa2018hmr,shin2024wham,wang2024tram,li2025multi,yang2026sam3dbody} are easy to deploy but rely entirely on visual evidence.
Furniture occlusion, motion behind objects and continuous video interruptions remove key evidence, increasing reconstruction errors, foot sliding and ground penetration.
An ideal system should work across venues and reconstruct motion stably under limited vision.

Lower-body motion involves continuous foot-ground interaction, with contact timing, load distribution and center of pressure characterizing gait.
Multimodal plantar sensors measure these cues across venues~\cite{santos2024insole}, and recent methods reconstruct motion from plantar signals alone~\cite{ponton2026step2motion,ying2025form,hori2026grip}.
However, local foot observations weakly constrain upper-body pose, while inertial integration accumulates trajectory drift.
Floor pressure mats~\cite{luo2021carpet,ren2025motionpro} provide world-frame contact positions but restrict activity to the sensing area.
Vision and touch are complementary: vision provides full-body appearance and world references, while plantar sensing supplies contact and motion cues independent of line of sight.

We present \ours, a visual-tactile reconstruction framework for visual failure, using monocular video and multimodal plantar signals comprising pressure, pressure-derived physical quantities and foot inertial signals.
Its two-stream pose network combines modality-specific encoding with shared decoding: body-part queries read both cross-attention streams, whose outputs update a shared motion representation through residual connections.
Modality-combination pre-training enables vision-only, touch-only and joint reconstruction; visual-degradation-aware adaptation then promotes tactile compensation as vision weakens, while a relative constraint limits interference under reliable vision.
During visual gaps, an independent tactile-inertial branch predicts displacement and orientation increments, continues the global trajectory from the entry state, and corrects it using both boundary states after vision returns.

We collect synchronized monocular video, plantar signals and optical motion capture data for release.
We evaluate pose, trajectory and physical plausibility under lower-body occlusion, scene occlusion and temporal dropout.
Joint input outperforms both single modalities in most visual-failure scenarios.
Our contributions are:
\begin{itemize}
\item \textbf{A unified visual-tactile framework for visual failure.}
One pose model supports vision-only, touch-only and joint inputs, exploiting complementary observations under available vision and recovering motion from wearable plantar signals during complete visual loss.
\item \textbf{Motion recovery from degradation to complete loss.}
Modality-combination pre-training and visual-degradation-aware adaptation enable tactile compensation as vision weakens.
An independent tactile-inertial branch continues root motion through visual gaps and corrects accumulated errors after vision returns.
\item \textbf{A systematic evaluation under visual failure.}
We evaluate pose, trajectory and physical plausibility, analyze modality contributions by occlusion level and body part, and assess recovery under degraded and absent vision.
\end{itemize}

\section{Related Work}
\label{sec:related}

\paragraph{Monocular human motion reconstruction}
Monocular motion reconstruction estimates body pose and global motion in world coordinates.
HMR~\cite{kanazawa2018hmr} regresses SMPL~\cite{loper2015smpl} parameters from a single image; subsequent methods recover world-frame motion: SLAHMR~\cite{ye2023slahmr} jointly optimizes human and camera motion, WHAM~\cite{shin2024wham} and TRAM~\cite{wang2024tram} recover global trajectories using camera motion estimates, and GVHMR~\cite{shen2024gvhmr} predicts motion in gravity-view coordinates.
Under occlusion or out-of-view motion, reconstruction relies on remaining visual evidence and motion priors.
PARE~\cite{kocabas2021pare} uses part attention to infer occluded parts from visible regions, GLAMR~\cite{yuan2022glamr} completes occluded and out-of-view motion through generative infilling, and HuMoR~\cite{rempe2021humor} regularizes optimization under noisy or incomplete observations with a motion prior.
Foot-ground contact is inferred visually: PhysCap~\cite{shimada2020physcap} and Rempe \etal~\cite{rempe2020contact} estimate contact from image-derived keypoints and impose physical constraints, while WHAM uses predicted contact probabilities to correct foot sliding and trajectories.
These methods maintain coherence through visual context and motion priors, but contact estimation becomes less constrained as lower-body evidence disappears.
Prolonged occlusion or video interruption thus motivates observations independent of line of sight.

\paragraph{Motion reconstruction from pressure and inertial sensing}
Pressure measures body-ground interaction to support pose and global motion reconstruction.
Intelligent Carpet~\cite{luo2021carpet} and MotionPRO~\cite{ren2025motionpro} recover pose or global trajectories from ground pressure, but their fixed sensors restrict activity to the instrumented area.
Wearable insoles integrate plantar pressure and inertial measurements without relying on pressure-mat coverage~\cite{santos2024insole}.
SolePoser~\cite{wu2024soleposer} estimates full-body pose using only a pair of insole sensors; PressInPose~\cite{gao2024pressinpose}, FoRM~\cite{ying2025form} and P2P-Insole~\cite{watanabe2025p2p} combine plantar pressure with inertial signals for full-body reconstruction; Step2Motion~\cite{ponton2026step2motion} reconstructs locomotion with a diffusion model and predicts root displacement separately.
However, foot-worn sensing primarily observes local contact and foot motion, providing weaker constraints on upper-body configuration and no direct measurement of world position.
Upper-body reconstruction thus depends on motion priors, while root-motion errors accumulate into trajectory drift.

\paragraph{Fusion of vision with pressure and inertial sensing}
Pan \etal~\cite{pan2023fusing} and RTOF~\cite{bao2024rtof} fuse monocular images with sparse IMUs to alleviate occlusion and depth ambiguity, but require inertial sensors on multiple body parts.
Pressure-based fusion improves visual reconstruction and physical plausibility using contact and load.
MMVP~\cite{zhang2024mmvp} uses insole pressure to supervise FPP-Net, which predicts plantar pressure and contact from visual observations; its monocular pipeline requires only video at inference.
MotionPRO's FRAPPE~\cite{ren2025motionpro} fuses RGB with measured ground pressure at inference to improve pose and global trajectories, but its pressure-only and RGB-pressure models are separate and both rely on a fixed pressure mat.
Yu \etal~\cite{yu2026insolefusion} inject insole pressure and acceleration into a lower-body branch and mask contiguous visual features during training, improving robustness under lower-body occlusion and short out-of-frame intervals.
Their formulation focuses on root-relative pose and does not address global motion during prolonged visual absence.

These studies leave open how plantar sensing can become the primary evidence in a shared pose model as vision degrades or disappears, while maintaining global motion.
\ours addresses this setting by unifying vision-only, touch-only and joint inputs in a shared pose network, continuing root motion through a separate tactile-inertial branch during visual interruptions, and correcting the trajectory with boundary states after vision returns.
\section{Method}
\label{sec:method}

\subsection{Problem Definition and Overview}
\label{sec:overview}
\paragraph{Problem definition}
Given a synchronized monocular video $\mathbf{X}_V$ of length $N$ and bilateral plantar signals $\mathbf{X}_T=(\mathbf{P},\mathbf{F},\mathbf{I})$---plantar pressure $\mathbf{P}$, pressure-derived contact and load features $\mathbf{F}$, and foot inertial signals $\mathbf{I}$, collectively the tactile modality---\ours recovers human motion whether vision is reliable, degraded, or completely lost.
For each frame it predicts the SMPL~\cite{loper2015smpl} joint rotations $\boldsymbol{\theta}_t\in\mathbb{R}^{24\times6}$ in the 6D representation, the world-frame root position $\mathbf{r}_t\in\mathbb{R}^3$, and the bilateral foot-contact probabilities $\mathbf{c}_t\in[0,1]^2$.
A single pose network handles the vision-only (V), touch-only (T), and joint (VT) configurations, denoted $\kappa\in\{\mathrm{V},\mathrm{T},\mathrm{VT}\}$, with shared parameters.

\paragraph{Visual conditions}
We construct occlusions by overlaying real object textures onto the images, and the occluded image is encoded as a whole.
For continuous visual loss, we zero the visual presence mask within the missing interval, or \emph{visual gap}, $\mathcal{G}=\{t_\text{in}+1,\dots,t_\text{out}-1\}$---where $t_\text{in}$ is the last visible frame before the interruption and $t_\text{out}$ the first visible frame after recovery---so visual reading is turned off for those frames and touch continues the reconstruction.

\begin{figure*}[t]
  \centering
  \includegraphics[width=0.90\linewidth]{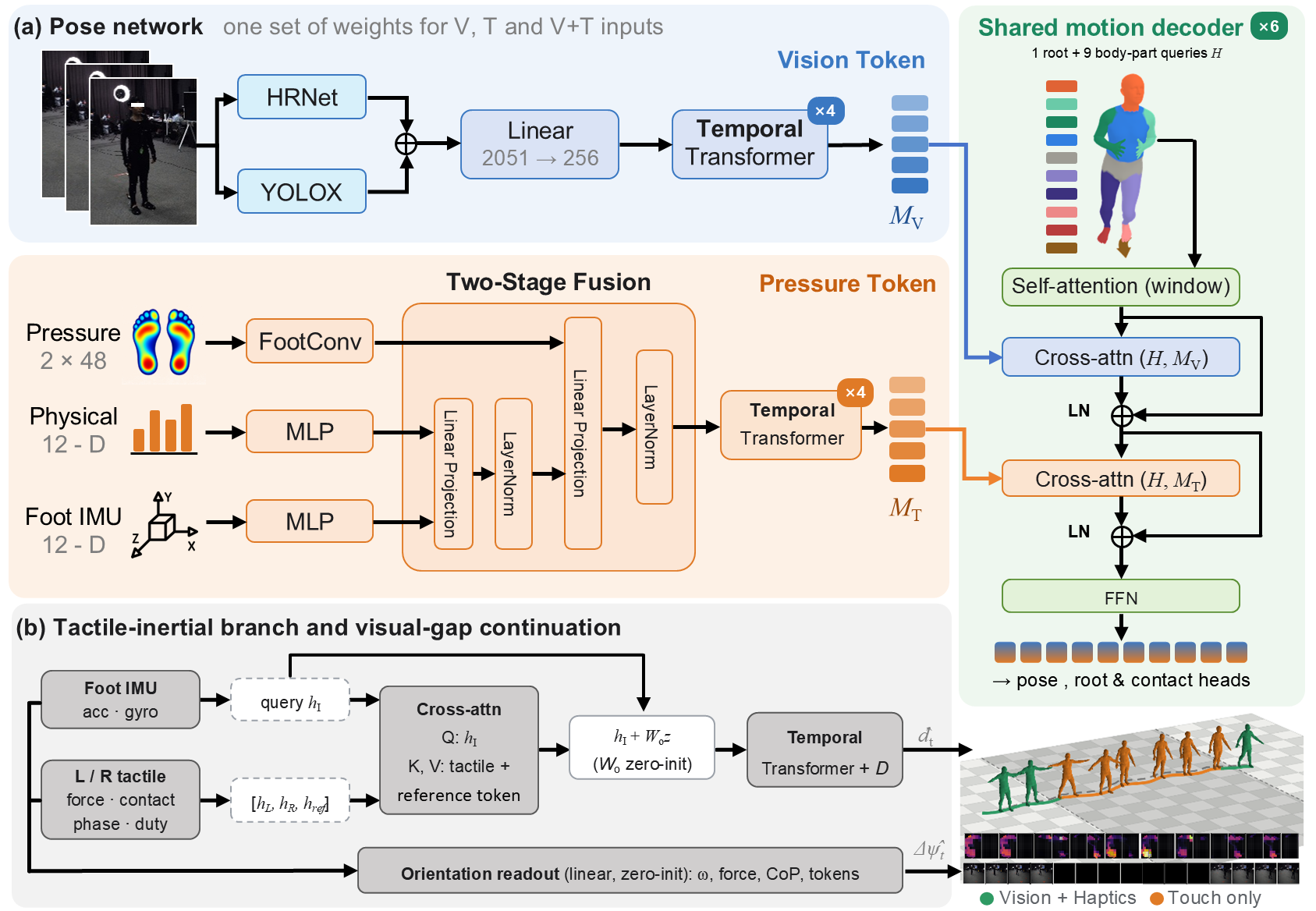}
  \caption{Overview of \ours.
(a)~Pose network: the shared motion decoder reads the visual and tactile memories with one root query and nine body-part queries, with the same parameters for all three inputs. (b)~Tactile-inertial branch: estimates root displacement and orientation for touch-only input and within visual gaps, with boundary-conditioned adaptation after vision returns.}
  \label{fig:method}
\end{figure*}

\paragraph{Overview}
\ours combines a shared pose network with an independent tactile-inertial branch (\cref{fig:method}).
With V or VT input, the pose network predicts joint rotations and root velocity.
With T input or during visual gaps, it predicts body configuration while the tactile-inertial branch accumulates displacement and orientation increments, replacing only the vertical-axis root orientation.
Within a gap, root motion is accumulated from the VT entry state and corrected after vision returns; touch-only input starts from the ground-truth first-frame position.

\subsection{Unified Visual-Tactile Pose Network}
\label{sec:pose}
\paragraph{Modality encoding}
The visual branch concatenates HRNet~\cite{sun2019hrnet} features with a person-box position and scale encoding and temporally encodes them into the visual memory $\mathbf{M}_V$; the tactile branch fuses pressure-derived and inertial features, then convolutional tokens of the raw pressure for the spatial load distribution, and temporally encodes them into the tactile memory $\mathbf{M}_T$.

\paragraph{Shared motion decoding}
Learnable queries for the root motion and each body part are related across parts and time by self-attention and then read the two memories in turn; with $\mathbf{H}^\ell$ the queries after self-attention,

\begin{equation}
\begin{aligned}
\mathbf{H}_m^\ell
=
\mathrm{LN}_m\Big(
\mathbf{H}_{\prec m}^\ell
+
a_m \odot
\mathrm{CA}_m(\mathbf{H}_{\prec m}^\ell,\mathbf{M}_m)
\Big), &\\
m\in\{\mathrm{V},\mathrm{T}\}. &
\end{aligned}
\label{eq:ca}
\end{equation}

where CA and LN denote cross-attention and layer normalization, and $a_V$, $a_T$ are per-frame modality presence masks.
The update of a missing modality is zeroed, so one structure handles all configurations and continuous visual loss, and no extra modality weights are used. The part queries regress the 6D joint rotations $\boldsymbol{\theta}_t$, the root query regresses the world-frame root velocity $\mathbf{v}_t$, and the contact head predicts $\mathbf{c}_t$ from the tactile representation.

\subsection{Modality-Combination Pre-training and Adaptation}
\label{sec:training}
\paragraph{Modality-combination pre-training}
For each training window, the presence masks enable the three configurations separately, and the same parameters are optimized with a common motion supervision $L_\text{pre}=\sum_\kappa\lambda_\kappa L_\text{motion}(\kappa)$, where $\lambda_\kappa$ are configuration weights and $L_\text{motion}$ supervises SMPL pose parameters, 3D joints, root motion and foot contact with auxiliary terms.
Unlike modality dropout~\cite{neverova2016moddrop}, which randomly samples input combinations, every window receives direct supervision under all three configurations.

\paragraph{Visual-degradation-aware adaptation}
Pre-training does not cover degraded vision together with touch, and the model cannot locate occlusions from pixel masks.
Adaptation keeps the plantar signals unchanged, constructs clean and degraded visual observations of the same window, and continues to iterate over the three inputs.
With $\mathcal{C}$ the set of visual conditions, the objective is
\begin{equation}
\begin{aligned}
L_\text{adapt}&=\sum_{c\in\mathcal{C}}\frac{w_c}{3}\sum_{\kappa}L_\kappa(c)+\lambda_\text{rel}L_\text{rel},\\
L_\text{rel}&=\max\!\big(0,\,L_\text{VT}(c_0)-\mathrm{sg}[L_\text{V}(c_0)]\big),
\end{aligned}
\label{eq:adapt}
\end{equation}
where $L_\kappa(c)$ is the sum of MPJPE and PA-MPJPE of configuration $\kappa$ under condition $c$, $w_c$ are condition weights, $c_0$ is the clean condition, and $\mathrm{sg}[\cdot]$ is stop-gradient.
In the first term, the T configuration preserves touch-only reconstruction; the one-sided term $L_\text{rel}$ penalizes the clean-vision joint error only when it exceeds the stop-gradient vision-only error, suppressing fusion interference when vision is reliable. The visual encoder is fixed, and only the tactile representations, temporal modules and motion prediction modules (including the root velocity head) are updated.

\subsection{Root Motion under Visual Loss}
\label{sec:trajectory}
Without vision, the root position and orientation must be inferred continuously from an initial state; an independently trained tactile-inertial branch estimates root motion increments to complete the trajectory within visual gaps.

\paragraph{Tactile-conditioned displacement}
Inertial signals describe foot motion, while plantar contact and gait phase provide support states and motion rhythm.
With the bilateral inertial encoding $\mathbf{h}^I_t$ as queries, we read the left and right tactile encodings $\mathbf{h}^L_t$, $\mathbf{h}^R_t$ and a learnable reference token $\mathbf{h}^\text{ref}$, and update the inertial representation residually:
\begin{equation}
\tilde{\mathbf{h}}_t=\mathbf{h}^I_t+\mathbf{W}_o\,\mathrm{CA}\big(\mathbf{h}^I_t,[\mathbf{h}^L_t,\mathbf{h}^R_t,\mathbf{h}^\text{ref}]\big),
\label{eq:disp}
\end{equation}
where $\mathbf{W}_o$ is a linear map and the reference token provides a reference independent of the current plantar observation.
A temporal Transformer and a displacement head regress the world-frame root displacement $\mathbf{d}_t$, accumulated from the entry position, and a parallel linear readout predicts orientation increments from angular velocities, plantar forces and tactile features, which replace the vertical-axis component of the root orientation; both use per-frame and multi-scale cumulative supervision.

\paragraph{Boundary-conditioned adaptation}
Displacement errors accumulate as the gap grows.
After vision is restored, we use the entry and exit positions and the movement direction on the recovery side to correct the rotation, scale and position offset of the horizontal displacements within the gap:
\begin{equation}
\mathbf{d}'^{\,xz}_t=s\,\mathbf{R}(\alpha)\,\mathbf{d}^{xz}_t+\mathbf{b},\qquad t\in\mathcal{G},
\label{eq:corr}
\end{equation}
where $\mathbf{R}(\alpha)$ is a global horizontal rotation, $s$ a scale and $\mathbf{b}$ a 2D bias, while the vertical component is kept.
Aggregated temporal features of the gap form three low-dimensional latents that read out these parameters; at test time, the network weights are fixed and only the offset $\Delta\mathbf{z}$ of the latents from the prior latents is optimized:
\begin{equation}
\Delta\mathbf{z}^\star=\argmin_{\Delta\mathbf{z}}\big(L_\text{pos}+\lambda_\text{dir}L_\text{dir}+\lambda_\text{reg}R(\Delta\mathbf{z})\big),
\label{eq:tta}
\end{equation}
where $L_\text{pos}$ enforces consistency with the entry and exit positions, $L_\text{dir}$ aligns the movement direction at the end of the gap with the recovery-side observation (both robust losses with tolerances), and $R(\Delta\mathbf{z})$, normalized by training-set statistics, keeps the latents close to the prior.
This posterior correction relies on observations after vision is restored.

\section{Experiments}
\label{sec:exp}

\subsection{Dataset and Evaluation Metrics}
\label{sec:setup}
We collect synchronized single-view video, bilateral plantar signals and optical motion capture ground truth from 9 subjects performing activities such as walking, running, jumping, sit-to-stand transitions and stair climbing.
We use four-fold cross-validation, with non-overlapping train, validation and test subjects in each fold.
Before participating, subjects were informed of the purpose of the study, the collected content (video, plantar signals and motion capture data) and how the data would be used and released, and agreed to the use of their data for research and public release; they may withdraw at any time and request deletion of their data, and faces in the videos will be blurred upon release.

Besides clean video, we degrade vision only: \emph{lower-body occlusion} overlays real object textures from the image bottom upward at 0--90\% (step 10\%), \emph{scene occlusion} projects a textured pillar with the calibrated camera on a scene subset, and \emph{temporal dropout} removes 10--60\% contiguous frames.

\paragraph{Evaluation metrics}
We report MPJPE (mean per-joint position error after pelvis alignment), PA-MPJPE (after Procrustes similarity alignment) and MPJRE (mean per-joint rotation error), as well as the MPJPE (pelvis-aligned) and PA-MPJPE (Procrustes-aligned) of the ankle and foot joints.
Global motion is evaluated with GlobalMPJPE (unaligned, in world coordinates), the root trajectory error (3D mean) and the root orientation drift relative to the first frame; within visual gaps, we use the RMS of the root position error in 3D and in the horizontal plane (2D).
Foot--ground interaction is evaluated with ground penetration and foot sliding during contact.
Results are weighted by valid frames within each fold and reported as mean $\pm$ std over the four folds; MPJRE and orientation drift are in degrees, all other metrics in mm.

\paragraph{Evaluation protocol}
In \cref{tab:main}, all methods in the vision and joint configurations align the root trajectory at the start of each segment, and all methods in the touch-only configuration start from the ground-truth first-frame position.

\paragraph{Compared methods}
We compare with the vision-based methods WHAM~\cite{shin2024wham}, GVHMR~\cite{shen2024gvhmr} and MMVP~\cite{zhang2024mmvp} (which uses contact information for training and vision only at inference), the tactile method Step2Motion~\cite{ponton2026step2motion}, and MotionPRO~\cite{ren2025motionpro}, which fuses RGB with a pressure mat, grouped by the inputs available at inference.

\subsection{Comparison with Existing Methods}
\label{sec:main}

\begin{table*}[t]
\centering
\footnotesize
\setlength{\tabcolsep}{4pt}
\begin{tabular*}{\linewidth}{@{\extracolsep{\fill}}cl ccccccc@{}}
\toprule
Input & Method & PA-MPJPE & MPJPE & Global & Root traj. & Orient. drift & Penetration & Sliding \\
\midrule
\multirow{4}{*}{V}
& GVHMR~\cite{shen2024gvhmr} & 53.84\pmstd{3.65} & 73.09\pmstd{5.39} & 290.92\pmstd{12.57} & 278.85\pmstd{11.96} & \textbf{4.77}\pmstd{0.63} & 30.74\pmstd{8.34} & 14.98\pmstd{1.18} \\
& MMVP~\cite{zhang2024mmvp} & 66.20\pmstd{4.05} & 97.17\pmstd{5.84} & 329.63\pmstd{76.22} & 316.32\pmstd{78.65} & 7.36\pmstd{0.17} & 23.64\pmstd{4.51} & 23.69\pmstd{4.24} \\
& WHAM~\cite{shin2024wham} & 51.89\pmstd{3.50} & 70.40\pmstd{4.26} & 273.69\pmstd{7.97} & 263.80\pmstd{7.26} & 10.36\pmstd{0.31} & 34.40\pmstd{10.01} & 16.55\pmstd{1.61} \\
& \textbf{\ours} & \textbf{42.39}\pmstd{3.10} & \textbf{58.25}\pmstd{4.74} & \textbf{207.53}\pmstd{21.42} & \textbf{244.79}\pmstd{24.96} & 4.89\pmstd{0.61} & \textbf{21.33}\pmstd{6.09} & \textbf{12.15}\pmstd{1.29} \\
\midrule
\multirow{2}{*}{T}
& Step2Motion~\cite{ponton2026step2motion} & 101.60\pmstd{3.65} & 184.39\pmstd{15.91} & 397.94\pmstd{63.62} & 340.88\pmstd{67.48} & 34.16\pmstd{4.97} & 64.30\pmstd{12.45} & \textbf{7.12}\pmstd{0.60} \\
& \textbf{\ours} & \textbf{63.56}\pmstd{6.29} & \textbf{90.29}\pmstd{6.81} & \textbf{302.02}\pmstd{64.69} & \textbf{284.59}\pmstd{65.34} & \textbf{8.25}\pmstd{0.43} & \textbf{47.90}\pmstd{6.35} & 13.71\pmstd{0.43} \\
\midrule
\multirow{2}{*}{VT}
& MotionPRO~\cite{ren2025motionpro} & 77.24\pmstd{2.22} & 103.76\pmstd{2.67} & \textbf{198.07}\pmstd{19.10} & \textbf{174.97}\pmstd{21.15} & 27.50\pmstd{1.42} & 49.26\pmstd{14.43} & 23.11\pmstd{1.53} \\
& \textbf{\ours} & \textbf{41.82}\pmstd{2.96} & \textbf{57.26}\pmstd{4.52} & 209.40\pmstd{21.05} & 248.07\pmstd{24.35} & \textbf{6.84}\pmstd{1.19} & \textbf{21.74}\pmstd{6.77} & \textbf{9.67}\pmstd{0.89} \\
\bottomrule
\end{tabular*}
\caption{Overall performance (mean $\pm$ std). Global: GlobalMPJPE; orientation drift in degrees, others in mm; best per group in bold.}
\label{tab:main}
\end{table*}

\cref{tab:main} compares configurations sharing the same trained pose network; T uses the tactile-inertial branch for root motion.

\paragraph{Pose reconstruction}
\ours lowers PA-MPJPE and MPJPE in all three input groups.
Its V and VT PA-MPJPE are 18.3\% and 45.9\% below WHAM and MotionPRO, respectively, but differ by only 0.57\,mm under clean vision.

\paragraph{Global motion}
V improves GlobalMPJPE over the visual baselines.
With identical first-frame initialization, T reduces Step2Motion's trajectory error from 340.88 to 284.59\,mm and orientation drift from 34.16\textdegree{} to 8.25\textdegree.
VT has lower orientation drift but higher GlobalMPJPE than MotionPRO, whose pressure mat provides ground-frame contact positions unavailable to wearable plantar sensing.

\paragraph{Foot-ground interaction}
V and VT reduce penetration and sliding relative to their baselines.
T reduces penetration but slides more than Step2Motion (13.71 \vs 7.12\,mm).
Adding touch reduces clean-condition sliding from 12.15 to 9.67\,mm, with a slight increase in penetration.

\subsection{Reconstruction under Visual Degradation}
\label{sec:robust}
\begin{figure*}[t]
  \centering
  \includegraphics[width=0.90\linewidth]{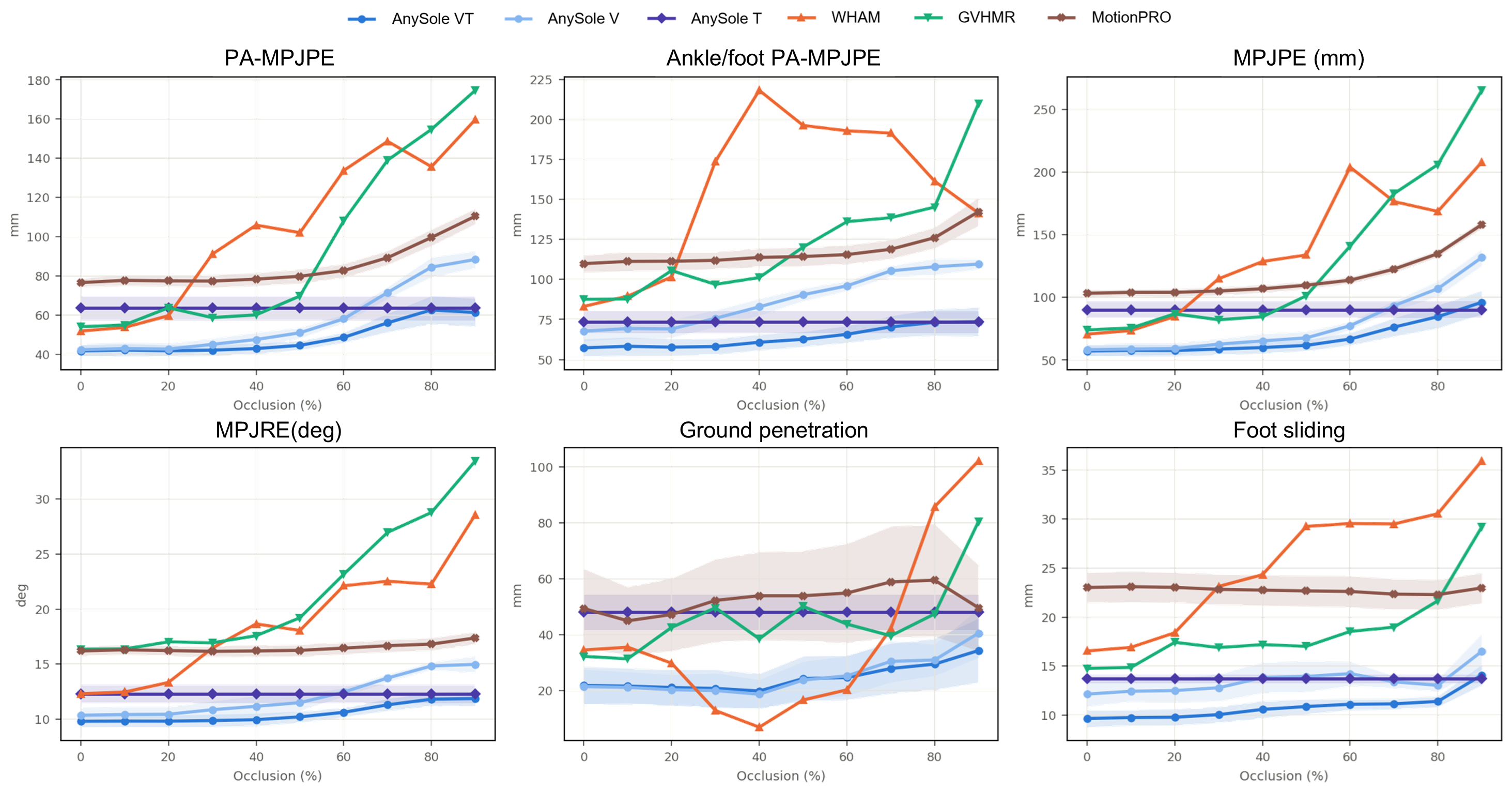}
  \caption{Reconstruction under 0--90\% lower-body occlusion. \ours T uses no vision; shaded areas denote the std across folds.}
  \label{fig:occ}
\end{figure*}

We examine whether the joint input retains the touch-only reconstruction ability as visual evidence weakens (\cref{fig:occ}).

\paragraph{Lower-body occlusion}
The joint input outperforms both single modalities at most levels and metrics: under low occlusion VT matches or surpasses V (with similar penetration); as occlusion grows, vision-only errors rise sharply while VT degrades gracefully, and even the V configuration of \ours degrades more slowly than WHAM and GVHMR; under severe occlusion VT approaches T in pose, ankle--foot, rotation and sliding errors with lower penetration. MotionPRO also degrades gracefully, but the joint output of \ours is lower on all six metrics.

\begin{table*}[t]
\centering
\footnotesize
\begin{tabular*}{\linewidth}{@{\extracolsep{\fill}}lcccccc@{}}
\toprule
Model & Clean vision & Occlusion 50\% & Occlusion 90\% & Dropout 40\% & Dropout 60\% & Scene occlusion \\
\midrule
\ours (joint) & \textbf{41.82} & \textbf{44.61} & \textbf{61.38} & \textbf{44.46} & \textbf{48.02} & \textbf{58.51} \\
\ours (vision) & 42.39 & 51.04 & 88.41 & 49.70 & 56.94 & 81.46 \\
\ours (touch) & 63.56 & 63.56 & 63.56 & 63.56 & 63.56 & 74.31 \\
WHAM~\cite{shin2024wham} & 51.89 & 102.08 & 159.76 & 52.34 & 58.88 & 104.53 \\
GVHMR~\cite{shen2024gvhmr} & 54.13 & 69.80 & 174.66 & 53.68 & 60.26 & 102.12 \\
MotionPRO~\cite{ren2025motionpro} & 76.62 & 79.84 & 110.47 & 77.37 & 79.81 & 119.29 \\
\bottomrule
\end{tabular*}
\caption{PA-MPJPE under visual degradation (mm). T uses no vision; scene occlusion uses the scene subset. The WHAM degradation results include a constant correction.}
\label{tab:robust}
\end{table*}

\paragraph{Cross-condition comparison}
Under the three degradation types (\cref{tab:robust}), VT has lower PA-MPJPE than both single modalities and lower pelvis-aligned ankle-foot MPJPE than V.
At 90\% lower-body occlusion, 60\% temporal dropout and scene occlusion, its PA-MPJPE improves over V by 27.03, 8.92 and 22.94\,mm, respectively.

\paragraph{Paired differences}
On identical frames, tactile benefits grow with occlusion.
At 90\%, VT reduces MPJRE by 3.11\textdegree{} and penetration by 6.21\,mm; sliding improves at every level.
However, touch-only MPJPE remains lower than joint MPJPE (90.29 \vs 96.12\,mm).

\subsection{Modality Contributions across Visual Conditions and Body Parts}
\label{sec:roles}
We compare V, T and VT on the same motion frames, compute part errors after whole-body PA alignment, and define $\Delta_T=E(\text{VT})-E(\text{V})$ and $\Delta_V=E(\text{VT})-E(\text{T})$ for adding touch and adding vision (negative values indicate improvement; \cref{tab:parts}).

\begin{table}[t]
\centering
\scriptsize
\setlength{\tabcolsep}{2.5pt}
\begin{tabular*}{\linewidth}{@{\extracolsep{\fill}}lcccccc@{}}
\toprule
Part & $\Delta_T$ clean & $\Delta_T$ 50\% & $\Delta_T$ 90\% & $\Delta_V$ clean & $\Delta_V$ 50\% & $\Delta_V$ 90\% \\
\midrule
Torso & $+0.16$ & $-0.40$ & $-14.08$ & $-15.43$ & $-14.24$ & $-2.98$ \\
Head \& neck & $+1.25$ & $-0.40$ & $-23.58$ & $-15.30$ & $-13.89$ & $-0.73$ \\
Left arm & $+3.51$ & $+0.35$ & $-34.20$ & $-28.72$ & $-26.82$ & $-2.17$ \\
Right arm & $+3.12$ & $+0.44$ & $-30.22$ & $-29.49$ & $-27.10$ & $-2.66$ \\
Left leg & $-1.98$ & $-10.43$ & $-19.68$ & $-17.29$ & $-13.39$ & $-2.89$ \\
Right leg & $-1.96$ & $-10.97$ & $-20.41$ & $-17.47$ & $-13.23$ & $-4.08$ \\
Left foot & $-10.65$ & $-28.97$ & $-37.57$ & $-15.57$ & $-10.74$ & $+2.03$ \\
Right foot & $-10.09$ & $-26.54$ & $-33.97$ & $-16.45$ & $-10.61$ & $-1.45$ \\
Root & $-0.41$ & $-2.06$ & $-11.02$ & $-18.03$ & $-16.21$ & $-4.83$ \\
\bottomrule
\end{tabular*}
\caption{Per-part modality contributions (mm, mean over four folds) after adding touch ($\Delta_T$) and adding vision ($\Delta_V$).}
\label{tab:parts}
\end{table}

\begin{figure*}[t]
  \centering
  \includegraphics[width=0.88\linewidth]{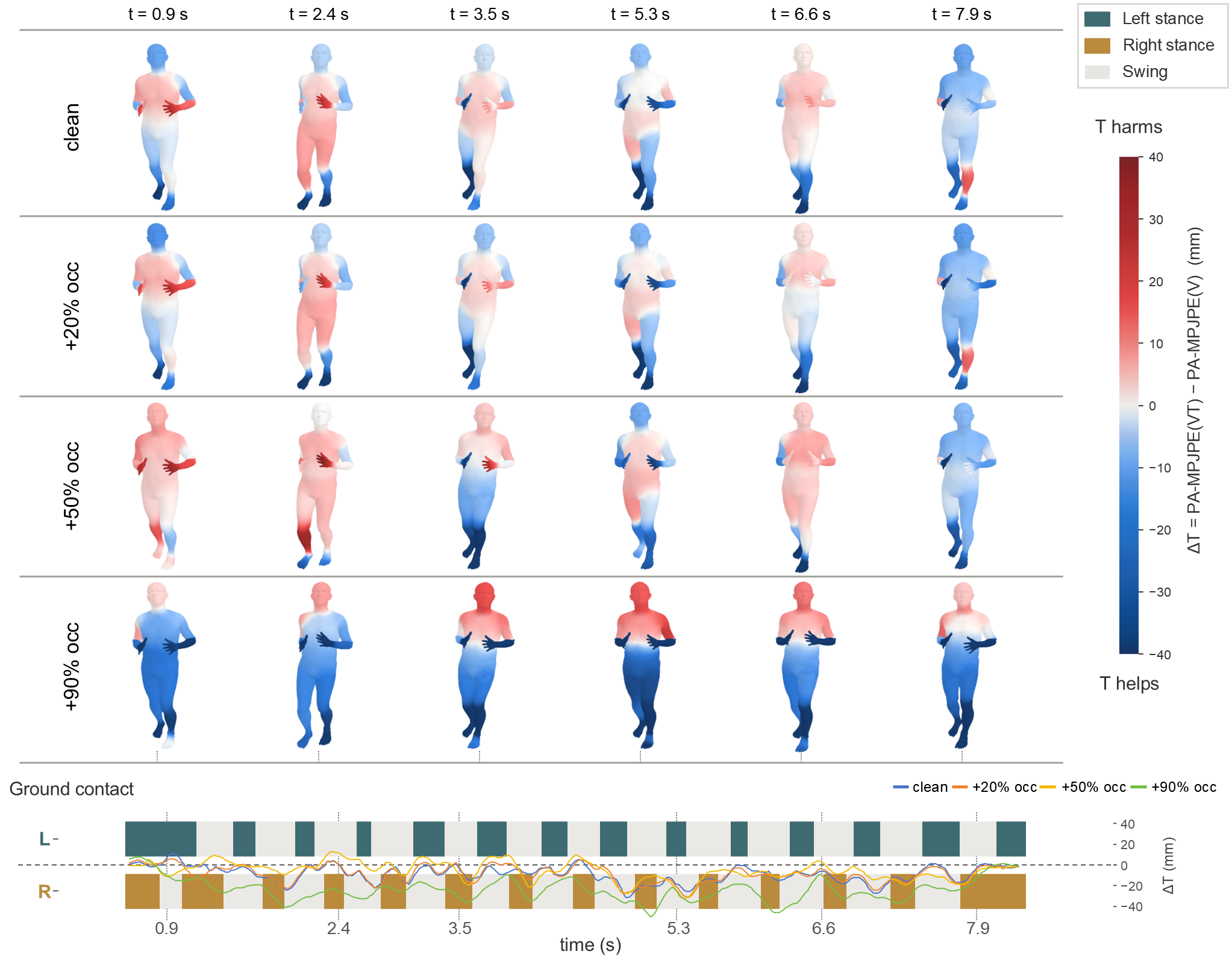}
  \caption{Time-varying contribution of touch to different body parts. Top: six moments of the same running trial (columns) under clean, 20\%, 50\% and 90\% lower-body occlusion (rows); colors show the per-joint $\Delta_T=\text{PA-MPJPE(VT)}-\text{PA-MPJPE(V)}$, with blue indicating reduced and red increased error after adding touch. Bottom: contact states of the left and right feet (dark: stance; light: swing) and the whole-body $\Delta_T$ over time under the four conditions.}
  \label{fig:roles}
\end{figure*}

\paragraph{Contribution of touch}
Under clean vision, touch mainly improves the feet and legs ($\Delta_T$ of $-10.65$ and $-10.09$\,mm for the two feet), while the errors of the head, neck and arms increase, more noticeably at the wrists and hands (\cref{fig:roles}).
As visual degradation becomes heavier, touch compensates the whole-body pose: at 90\% occlusion, $\Delta_T$ is negative for all parts, reaching $-34.20$ and $-30.22$\,mm for the left and right arms.

\paragraph{Contribution of vision}
Under clean conditions, $\Delta_V$ is negative for all parts and vision is the dominant modality for whole-body reconstruction.
This benefit shrinks with occlusion: at 90\%, most parts improve by only a few millimeters and $\Delta_V$ of the left foot turns to $+2.03$\,mm, indicating that severely impaired visual evidence may interfere with foot poses that touch could have recovered.

\paragraph{Time-varying contribution}
In \cref{fig:roles}, the contribution of a part varies over the motion and across parts, so the role of touch depends on body part, visual condition and gait phase.

\subsection{Ablation Study}
\label{sec:ablation}
All variants use the same residual fusion and the joint input (\cref{tab:ablation}): w/o adaptation evaluates the pre-trained model directly; w/o combination pre-training pre-trains with the joint input only, with the subsequent adaptation unchanged; w/o encoder adaptation freezes the tactile encoder and temporal modules during adaptation and updates only the pose prediction head (including the root velocity head); w/o occlusion training adapts with clean vision only.

\begin{table}[t]
\centering
\scriptsize
\setlength{\tabcolsep}{2pt}
\begin{tabular*}{\linewidth}{@{\extracolsep{\fill}}llccccc@{}}
\toprule
Model & Metric & Clean & Occ.\,20\% & Occ.\,50\% & Occ.\,90\% & Scene \\
\midrule
\multirow{2}{*}{\textbf{\ours}} & PA-MPJPE & 41.82 & 41.90 & \textbf{44.61} & \textbf{61.38} & \textbf{58.51} \\
& GlobalMPJPE & 209.40 & 230.16 & 264.41 & 594.98 & \textbf{359.10} \\
\midrule
\multirow{2}{*}{w/o adaptation} & PA-MPJPE & 42.74 & 43.74 & 53.75 & 86.29 & 67.03 \\
& GlobalMPJPE & 211.87 & 233.85 & 269.13 & 603.29 & 370.50 \\
\midrule
\multirow{2}{*}{\parbox{1.6cm}{w/o combination pre-training}} & PA-MPJPE & 42.15 & 42.15 & 44.99 & 63.10 & 60.24 \\
& GlobalMPJPE & 245.12 & 254.37 & 268.47 & \textbf{581.26} & 503.74 \\
\midrule
\multirow{2}{*}{\parbox{1.6cm}{w/o encoder adaptation}} & PA-MPJPE & 43.71 & 43.60 & 47.02 & 62.93 & 59.69 \\
& GlobalMPJPE & 211.75 & 233.64 & 270.41 & 603.72 & 362.19 \\
\midrule
\multirow{2}{*}{\parbox{1.6cm}{w/o occlusion training}} & PA-MPJPE & \textbf{39.99} & \textbf{40.90} & 52.01 & 87.48 & 66.71 \\
& GlobalMPJPE & \textbf{207.41} & \textbf{228.69} & \textbf{264.08} & 599.04 & 364.45 \\
\bottomrule
\end{tabular*}
\caption{Training strategy ablation (joint input, mm, mean over four folds). The best result for each condition and metric is in bold.}
\label{tab:ablation}
\end{table}

\paragraph{Adaptation and occlusion training}
w/o adaptation is close to \ours on clean data but 24.91\,mm worse at 90\% occlusion, as pre-training does not cover degraded vision; clean-only adaptation gives the lowest clean PA-MPJPE (39.99\,mm) but 87.48\,mm at 90\%, as fusion learned under reliable vision does not generalize.

\paragraph{Pre-training and representation updating}
Without modality-combination pre-training, pose errors change little, but GlobalMPJPE rises by 35.72 and 144.64\,mm under clean conditions and scene occlusion, showing that the common supervision of the three configurations mainly benefits global accuracy.
Restricting adaptation to the pose prediction head increases PA-MPJPE under all five conditions (\eg, 47.02 \vs 44.61\,mm at 50\% occlusion), so updating the tactile representation further improves pose reconstruction.
Removing pre-training or freezing the encoder even yields lower penetration under some conditions (\eg, 30.27 and 30.42 \vs 34.23\,mm at 90\% occlusion), since adaptation does not directly optimize penetration and pose accuracy and penetration do not always improve together.

\subsection{Root Trajectory Continuation under Visual Interruption}
\label{sec:traj}
Short and long interruptions without any visual input are built with scene and half-plane occlusion to test local path recovery and long-range drift, over running, back-and-forth walking, lateral stepping and circular running. All methods share the entry position as initial root position; for short intervals, the entry and exit positions and motion direction are actual VT outputs. Errors are root position RMS over valid frames in the interval (3D with height; 2D horizontal).

\begin{table}[t]
\centering
\scriptsize
\setlength{\tabcolsep}{3pt}
\begin{tabular*}{\linewidth}{@{\extracolsep{\fill}}lcccc@{}}
\toprule
& \multicolumn{2}{c}{Short interval} & \multicolumn{2}{c}{Long interval} \\
\cmidrule(lr){2-3}\cmidrule(l){4-5}
Method & 3D & 2D & 3D & 2D \\
\midrule
MotionPRO~\cite{ren2025motionpro} & 327.4 & 323.2 & 265.1 & 260.2 \\
Step2Motion~\cite{ponton2026step2motion} & 259.5 & 253.1 & 265.6 & 258.9 \\
\ours (entry state only) & 223.6 & 215.2 & 246.8 & 238.7 \\
\textbf{\ours (boundary-conditioned adaptation)} & \textbf{167.4} & \textbf{157.6} & \textbf{177.6} & \textbf{168.4} \\
\bottomrule
\end{tabular*}
\caption{Root trajectory continuation errors within visual interruptions (RMS of the root position, mm, aggregated over actions). Boundary-conditioned adaptation uses positions and movement directions on the recovery side.}
\label{tab:traj}
\end{table}

\paragraph{Entry state only}
Without boundary-conditioned adaptation, \ours reaches 3D errors of 223.6 and 246.8\,mm on short and long intervals, 13.8\% and 7.1\% below Step2Motion, with lower 2D errors than both baselines, showing that the tactile-inertial branch can continue root motion without any visual input.

\begin{figure}[t]
  \centering
  \includegraphics[width=\linewidth]{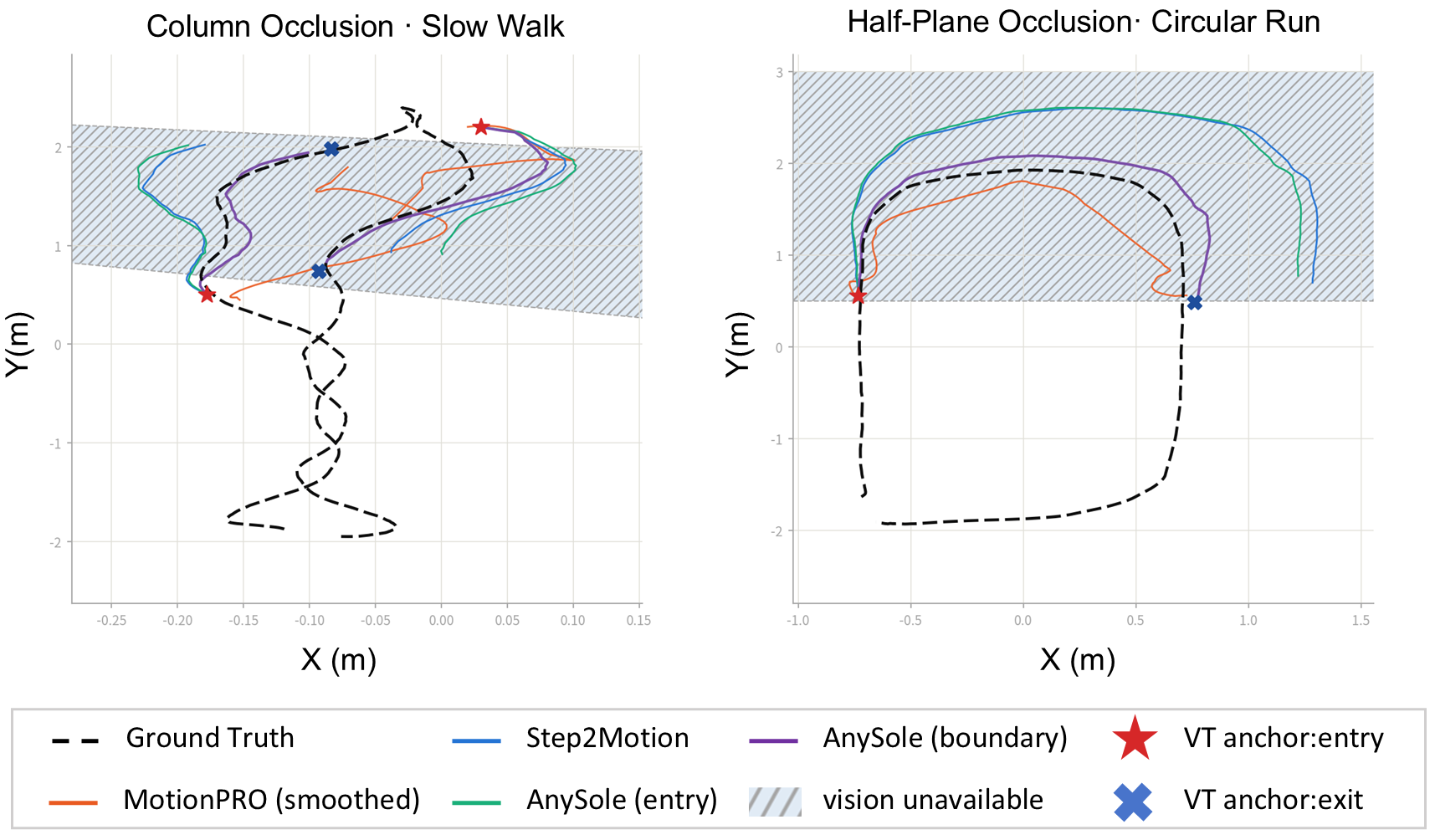}
  \caption{Root trajectories (top view) for slow walking under pillar occlusion (left) and circular running under half-plane occlusion (right). Shaded: vision unavailable; stars/crosses: entry/exit positions; MotionPRO smoothed for display; unequal axis scales on the left.}
  \label{fig:traj}
\end{figure}

\paragraph{Boundary-conditioned adaptation}
After vision returns, adaptation with the exit position and movement direction reduces the 3D errors to 167.4 and 177.6\,mm, 25.1\% and 28.0\% below the entry-state-only results, as recovery-side observations constrain the accumulated displacement.
For running on long intervals, the error drops from 480.0 to 196.3\,mm, whereas some short-interval actions show increased errors, indicating that adaptation depends on the boundary observations and the prior latents.
In \cref{fig:traj}, inertial displacement without adaptation (\ours, Step2Motion) drifts in scale and heading on the long interval, MotionPRO still shows local deviations despite its mat, and the exit constraints bring \ours close to the ground truth.

\section{Limitations and Conclusion}
\label{sec:conclusion}

\paragraph{Limitations}
Although \ours demonstrates visual-tactile complementarity, fusion benefits vary with motion phase and body part.
Under the same visual condition, a body part may benefit from touch or incur increased error at different moments.
Our temporal modeling does not fully suppress this interference, leaving room to improve fusion consistency.

Tactile cues vary across time scales: short windows capture local contact and motion states, while longer windows reveal gait rhythm and periodicity.
Future work will explore multi-time-scale fusion combining short-term states with longer-term gait memory, adapting their use to visual availability and gait changes.

\paragraph{Conclusion}
We presented \ours, a visual-tactile motion reconstruction framework for visual-failure scenarios.
Modality-specific encoding and shared decoding provide unified representations for vision-only, touch-only and joint inputs.
Modality-combination pre-training and visual-degradation-aware adaptation enable tactile compensation as vision weakens while limiting interference under reliable vision.
Across all lower-body occlusion levels, joint PA-MPJPE is lower than that of either modality, and tactile benefits extend from the feet and legs to the whole body as occlusion increases.
During visual interruptions, the tactile-inertial branch continues root motion from the entry state and corrects trajectory errors using boundary observations after vision returns.
These findings support visual-tactile reconstruction under degraded or absent vision.

\section*{LLM Usage Statement}
We used ChatGPT to help organize experimental results, polish the text and format result tables.
All experiments, model training and evaluation were conducted by the authors.
{
    \small

}

\end{document}